\documentclass{article}

\usepackage{microtype}
\usepackage{graphicx}
\usepackage{subcaption}
\usepackage{booktabs}
\usepackage{placeins}
\usepackage{hyperref}

\usepackage{algorithm}
\usepackage{algorithmic}

\usepackage[preprint]{icml2027}
\renewcommand{\today}{December 2026}
\AtBeginDocument{\hypersetup{pdfsubject={}}}

\usepackage{amsmath}
\usepackage{amssymb}
\usepackage{mathtools}
\usepackage{amsthm}
\usepackage[capitalize,noabbrev]{cleveref}

\theoremstyle{plain}
\newtheorem{theorem}{Theorem}[section]
\newtheorem{proposition}[theorem]{Proposition}

\newtheorem{corollary}[theorem]{Corollary}
\theoremstyle{definition}
\newtheorem{definition}[theorem]{Definition}
\newtheorem{assumption}[theorem]{Assumption}
\crefname{assumption}{Assumption}{Assumptions}
\theoremstyle{remark}
\newtheorem{remark}[theorem]{Remark}

\newcommand{\R}{\mathbb{R}}

\newcommand{\cT}{\mathcal{T}}
\newcommand{\cM}{\mathcal{M}}

\newcommand{\MMD}{\mathrm{MMD}}

\newcommand{\SO}{\mathrm{SO}}
\newcommand{\Ogroup}{\mathrm{O}}
\newcommand{\Law}{\mathrm{Law}}
\newcommand{\swirl}{\textsc{SWIRL}}

\icmltitlerunning{SWIRL: Isometry-Invariant Kernel Tests for Stochastic Trajectories}

\begin{document}

\twocolumn[
\icmltitle{SWIRL: Isometry-Invariant Kernel Tests for\\ Comparing Stochastic Trajectories}

\icmlsetsymbol{equal}{*}

\begin{icmlauthorlist}
\icmlauthor{Deven Shidfar}{math}
\icmlauthor{Riddhi Battu}{math}
\icmlauthor{Manu Madhav}{sbme}
\icmlauthor{Khanh Dao Duc}{math}
\end{icmlauthorlist}

\icmlaffiliation{math}{Department of Mathematics, University of British Columbia, Vancouver, Canada}
\icmlaffiliation{sbme}{School of Biomedical Engineering, University of British Columbia, Vancouver, Canada}

\icmlcorrespondingauthor{Khanh Dao Duc}{khanh.daoduc@ubc.ca}

\icmlkeywords{kernel two-sample tests, maximum mean discrepancy, isometry invariance, optimal transport, comparing dynamical systems, stochastic processes, neural dynamics}

\vskip 0.3in
]

\printAffiliationsAndNotice{}

\begin{abstract}
Trajectories from different recordings often come in coordinate frames that differ by an
arbitrary rotation or reflection, which must be discounted to compare their dynamics.
Existing invariant methods either discard time or return one distance per pair of recordings,
without statistical guarantees or an account of what differs. We introduce \swirl{} (Stratified Wasserstein for
Isometry-invariant Representation Likeness), a kernel between recordings that is invariant
to isometries of each frame and needs no alignment or optimization between pairs. It compares the laws of two descriptors
of time-lagged states, step length and oriented circulation, together with the occupancy.
Its two-sample and independence tests have exact level, are consistent against any
difference in the laws of the descriptors, and show which time scales drive a difference;
for isotropic Markov processes these laws determine the process up to rotation, so the
kernel is characteristic. In simulations, \swirl{} stays close to the best invariant method
for every type of change we test, whereas each alternative is much weaker on at least one,
and it separates classes of attractors from a single trial without the tuning that dynamical
similarity analysis needs. In experimental recordings, it follows changes in hippocampal
dynamics that point-cloud and dynamical-similarity comparisons miss, and recognizes individuals from one wearable sensor more often
than any other method given the same signal. With settings fixed in
advance, \swirl{} thus provides one interpretable test of whether, and at which time scales,
dynamics differ across unaligned recordings.
\end{abstract}

\section{Introduction}
\label{sec:intro}

Many questions in machine learning applied to the real world involve comparing trajectories across
recordings. Does a manipulation change how a neural population evolves? Do older adults walk
differently from younger ones? The answer is a test over recordings, yet recordings often
come in different coordinate frames: the axes of a wearable sensor change with every placement on
the body, and those of a neural embedding such as CEBRA \citep{schneider2023learnable} with every
session it is fitted to.

A natural solution is to align the recordings first, but alignment errors then carry over to the
comparison: noise can flip the principal axes \citep{yurtman2017activity} of a nearly symmetric
trajectory, and a shared template \citep{gower1975generalized} is drawn towards the larger group
when group sizes are unequal. Methods that also match the states are costly, with a non-convex
problem for every pair. Avoiding alignment has its own price. Invariant comparisons of point
clouds \citep{memoli2011gromov} ignore the order of the states.
Comparisons of dynamics, such as dynamical similarity analysis (DSA;
\citealp{ostrow2023beyond}), do not say what differs and do not define a characteristic kernel, so tests built on them have
no general consistency guarantee.

\begin{figure*}[t]
  \centering
  \includegraphics[width=\textwidth]{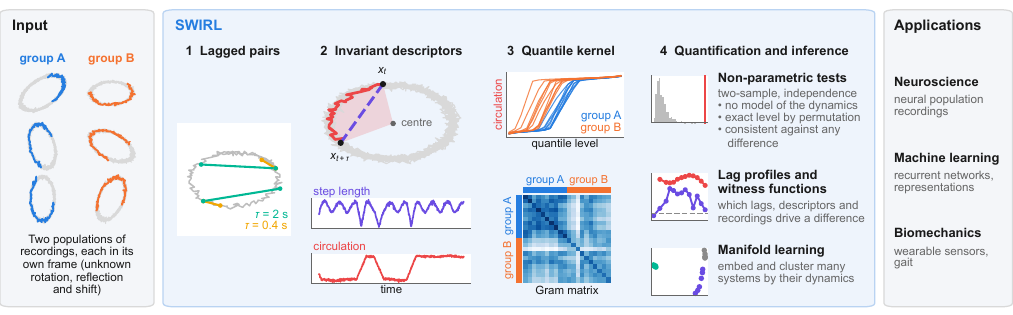}
  \caption{\swirl{} at a glance. Input: two populations of recordings, each recording in its
  own coordinate frame, known only up to an isometry $x\mapsto Rx+b$; the question is whether
  the populations share their dynamics. \swirl{}: (1) states are paired at a grid of lags;
  (2) each pair or window is reduced to its step length and oriented circulation (chord
  and swept area; curves at one lag), which take identical values in every frame;
  (3) the law of each descriptor at each lag is embedded by its quantile function, one curve
  per recording, and the per-term kernels are summed into one Gram matrix; (4) the kernel compares
  groups and systems: tests, lag profiles and witnesses, and manifold learning, which embeds the attractors of \cref{sec:exp-dsa}. Plots are from simulations.}
  \label{fig:overview}
\end{figure*}

We introduce \swirl{}, a kernel between recordings that keeps the dynamics while discarding the
frame (\cref{fig:overview}). To capture the dynamics, we lift each recording from single states
 to time-lagged pairs, on which a change of frame acts by the same
isometry on both states. To discard the frame without alignment, \swirl{} reduces each pair, or
each window, to descriptors that take the same value in every frame: the step length and the oriented circulation swept over the window. At each lag, the law of each descriptor is
embedded by its quantile function, and the occupancy by the stratified Wasserstein embedding \citep{zhao2026stratified}.
Features are computed once per recording, and a sum of Gaussian kernels over lags and
descriptors enters standard Maximum Mean Discrepancy (MMD) and Hilbert--Schmidt Independence Criterion (HSIC) tests \citep{gretton2008kernel, gretton2012kernel}. Our contributions are as follows:

\begin{itemize}
  \item \textbf{A kernel between recordings}, invariant to isometries of each frame, that
        compares the laws of lagged descriptors and the occupancy with no alignment or
        optimization between pairs (\cref{sec:method}).
  \item \textbf{Interpretable tests}, with exact level under exchangeability, whose statistic
        splits over lags and descriptors into a profile of the time scales that drive a
        rejection (\cref{sec:tests}).
  \item \textbf{Theoretical guarantees}: without assuming stationarity, the tests are
        consistent against every difference in the laws of the embedded descriptors; for isotropic
        Markov processes, these laws determine the process up to rotation, so the kernel is
        characteristic (\cref{sec:theory}).
  \item \textbf{An evaluation on simulated and experimental dynamics}: \swirl{} stays within $0.16$ in power of the best invariant
        method on every simulated change, where each alternative falls far behind on at least
        one (\cref{sec:experiments}).
\end{itemize}

\section{Related Work}
\label{sec:related}

\paragraph{Invariant comparison of point clouds.}
Registration \citep{gower1975generalized, kabsch1976solution, yurtman2017activity} needs
matched points or a cloud without symmetries. Gromov--Wasserstein distances \citep{memoli2011gromov,
vayer2020fused} need neither: they compare pairwise distances within each cloud, at the price of a non-convex problem for every pair
\citep{peyre2016gromov}; they are blind to reflections, which a multilinear extension
can tell apart \citep{soubrier2026beyond}. The stratified Wasserstein kernel
\citep{zhao2026stratified} embeds each cloud once, through its ranked local distance
profiles, and is characteristic. \swirl{} extends the stratified Wasserstein method, using it as its static term and adding the dynamics.

\paragraph{Comparing dynamics across frames.}
Dynamical similarity analysis
\citep{ostrow2023beyond}, accelerated by fastDSA \citep{behrad2025fast}, matches
delay-embedded linear models \citep{schmid2010dynamic} up to conjugacy, KoopSTD
\citep{zhang2025koopstd} refines this comparison across timescales, and MARBLE
\citep{gosztolai2025marble} learns a representation of local flow fields. All compare
fitted models, where \swirl{} compares the laws of the data. Causal optimal
transport \citep{nejatbakhsh2025comparing} is the closest to our work, as it compares noisy dynamics
up to rotations, but between Gaussian processes on trial-aligned time; \swirl{} assumes
neither Gaussianity nor a common time origin. %

\paragraph{Optimal transport for dynamical systems and processes.}
Other transport distances take time into account by comparing delay-embedded distributions
\citep{muskulus2011wasserstein} or coupling the transitions of Markov chains
\citep{oconnor2022optimal}, but both need a cost between states, and hence shared coordinates.
\citet{cohen2021aligning} remove this requirement to align two individual series in time.
\swirl{} compares features of recordings, not paths.

\paragraph{Kernel methods for time series.}
Kernel autocovariance and transfer operators \citep{klus2020eigendecompositions,
mollenhauer2022kernel} describe the same object as \swirl{}, the joint law of states a lag
apart, but in fixed coordinates. Signature kernels \citep{kiraly2019kernels,
salvi2021signature} compare whole paths and give MMD tests on the laws of stochastic processes
\citep{chevyrev2022signature}, but they too need shared coordinates. The HSIC
\citep{gretton2005measuring, gretton2008kernel, chwialkowski2014kernel} reduces this law to
the strength of the dependence; its profile across lags is invariant to isometries and is
one of our baselines.

\paragraph{Lagged distances, signed areas and inertial sensing.}
Our descriptors have a long history (Appendix~A).\footnote{Appendices~A--E, which also contain Figures~4--13, Tables~3--10, Algorithm~1 and Lemma~B.1, are in the supplementary material, which is not included in this version.} Step lengths underlie the mean squared displacement of
single-particle tracking \citep{qian1991single} and movement models in ecology
\citep{morales2004extracting}, signed areas reveal broken detailed balance
\citep{battle2016broken} and rotational neural dynamics \citep{churchland2012neural}, and
gait dynamics images \citep{zhong2014sensor} use the invariance of lagged pairs to classify
walkers. \swirl{} turns these quantities into a kernel across lags, with
each recording in its own frame.

\section{Method}
\label{sec:method}

\subsection{Setting}
\label{sec:setting}
Each sample, or \emph{recording}, $X = (x_t)_{t=1}^{T}$ is a trajectory in $\R^k$ sampled every $\Delta t$. %
The frame of each recording is known only up to a rigid motion $x\mapsto Rx+b$ with rotations in the special orthogonal group $R \in G = \SO(k)$
(frames are right-handed, as for physical sensors), and $R$ and the offset $b$ differ from one
recording to the next. The descriptors below are invariant under the full orthogonal group $\Ogroup(k)$. For planar dynamics with $k\ge3$ this loses nothing (\cref{rem:reversibility}); otherwise it loses only chirality, which
the $\SO(k)$-only marks of Remark~A.2 recover.
We assume that each recording is centred on its own time average,
$\tilde x_t = x_t - \bar x$; since the mean moves with the data, this removes the
translation $b$ and leaves $G$ acting linearly, $\tilde x_t \mapsto R\tilde x_t$.

\label{sec:normalization}%
Two optional normalizations, applied to each recording separately, remove differences in
amplitude or speed. \emph{Scale} divides the centred states by their root-mean-square norm over
the whole recording, $(T^{-1}\sum_t\|\tilde x_t\|^2)^{1/2}$, which extends the invariance to
similarities. \emph{Tempo and scale}, for periodic signals (\cref{sec:exp-gait}), also divides
time by the recording's period, estimated from the autocorrelation of $\|x_t\|$, so that time is
measured in cycles (Appendix~C.2). Rotations and reflections change neither constant, but the period
depends on the origin, which must be known.

\subsection{Lagged Pairs}
\label{sec:lagged}
We lift each recording to pairs of states separated by a time lag and work with these pairs.
\begin{definition}[Lagged law]
\label{def:lagged}
For a lag $\tau$ (in seconds) with number of time steps $k_\tau = \mathrm{round}(\tau/\Delta t)$, the lagged
law of a stationary process is $\pi_\tau = \Law(x_t, x_{t+k_\tau})$ on $\R^k\times\R^k$,
with empirical estimate
$\hat\pi_\tau = n_\tau^{-1}\sum_t \delta_{(x_t,\,x_{t+k_\tau})}$ over the $n_\tau$ start
times whose pair lies within one uninterrupted segment of the recording, where $\delta_z$ is
the Dirac measure (unit point mass) at $z$. The lagged law decomposes as
$\pi_\tau(dx,dy) = \mu(dx)\,P_\tau(x,dy)$, combining the occupancy $\mu$ and the
transition kernel $P_\tau$.
\end{definition}
Embedding the cloud of pairs directly would lose how far apart the two states are, since its
distances do not change when all first states and all second states are rotated separately
(Appendix~A). We therefore reduce each pair, or window, to invariant descriptors.

\subsection{Invariant Descriptors}
\label{sec:descriptors}
The following two descriptors are computed in each recording's own coordinates, and both are unchanged by
its isometries in any dimension $k$ (\cref{prop:invariance}).
Remark~A.2 lists variants for other settings, such as a shared external
orientation, recordings whose centre drifts, or frames of known handedness.

\paragraph{Step length.} Our first invariant descriptor is the Euclidean distance
$s^\tau_t = \|x_{t+k_\tau} - x_t\|$, which measures speed, persistence
and switching. It is a complete invariant for isotropic processes on spheres and
on rings in $\R^3$ (\cref{sec:theory}), but it is symmetric in time, blind to the
direction of travel, and on a ring it aliases after half a lap.

\paragraph{Oriented circulation.} A bias in the direction of travel barely changes step lengths, so we
also follow the direction over windows. For a given coarse step of $h$ samples we define the area forms
\begin{equation}
\label{eq:areaform}
W_j = \tfrac12\, \tilde x_j \wedge (\tilde x_{j+h} - \tilde x_j)
    = \tfrac12\, \tilde x_j \wedge \tilde x_{j+h},
\end{equation}
antisymmetric $k\times k$ matrices, equivalently vectors of their $k(k-1)/2$ entries
above the diagonal. Let $P$ be the unit top eigenvector of the second moment
$n^{-1}\sum_j W_j \otimes W_j$ over the $n$ area forms, the recording's principal circulation plane, which we
assume is unique, and
$w_j = \langle W_j, P\rangle$. With $r_\tau = \max\!\big(1, \mathrm{round}(k_\tau/h)\big)$
coarse steps per window, our second invariant descriptor is the circulation over $[t, t+\tau]$, given by
\begin{equation}
\label{eq:circulation}
\Delta\alpha_\tau(t) = \sum_{m=0}^{r_\tau-1} w_{t+mh},
\end{equation}
the signed area swept around the recording's centre, projected on its own circulation
plane. It keeps the direction of travel and accumulates over successive turns. The sign
of $P$ is arbitrary, so circulation is defined up to one global flip of the recording (\cref{rem:reversibility}). We choose the sign that makes the
net circulation nonnegative. Using cumulative sums of the $w_j$,
\eqref{eq:circulation} costs $O(n)$ per lag, regardless of the window length. The coarse step $h$ should be long
enough for the state to move further than the noise in $\tilde x_j$, which enters every area
form, and short enough for the straight segment from $\tilde x_j$ to $\tilde x_{j+h}$ to follow
the path; otherwise the swept area is distorted and can even change sign. We fix
$h$ per experiment (Table~3).

\subsection{Per-Lag Embedding and Multi-Lag Kernel}
\label{sec:kernel}
For each lag $\tau$ and descriptor $d\in\{s,\alpha\}$, the law of the descriptor
values is embedded by its quantile function on $q$ midpoint levels
$u_\ell = (\ell - \tfrac12)/q$,
$\Phi_{\tau,d}(X) = \big(F^{-1}_{\tau,d}(u_\ell)\big)_{\ell=1}^{q}$. The full
quantile function is injective on laws and isometric from $W_2$ to $L^2(0,1)$
\citep[Remark~2.30]{peyre2019computational}; $q$ levels
approximate it, within $16R^2/q$ in squared distance for laws on $[-R,R]$
(Appendix~B.1). The static term $\Phi_0$, which involves no lag or descriptor, is the
stratified Wasserstein embedding of the
centred states \citep{zhao2026stratified}, computed on a random subsample of them
(Appendix~C.3). Each term yields a Gaussian kernel
$k_{\tau,d}(X,Y) = \exp\!\big(-\|\Phi_{\tau,d}(X)-\Phi_{\tau,d}(Y)\|^2/(2\sigma_{\tau,d}^2)\big)$,
with $\sigma_{\tau,d}$ the median pairwise distance over the sample
(Appendix~C.1), and $\Phi_0$ yields $k_0$ in the same way. Flipping a recording maps its circulation quantiles
$Q(u)\mapsto -Q(1-u)$, an isometry of the embedding space. Writing $Y^-$ for the
flipped recording, we remove the arbitrary sign of $P$ by computing
\begin{equation*}
\bar k_{\tau,\alpha}(X,Y) = \tfrac12\big[k_{\tau,\alpha}(X,Y) + k_{\tau,\alpha}(X,Y^-)\big].
\end{equation*}
The kernel is
\begin{multline}
\label{eq:kernel}
K(X,Y) = \beta_0\, k_0(X,Y)\\
  + \sum_{\tau\in\cT}\Big[ \beta_{\tau,s}\, k_{\tau,s}(X,Y)
       + \beta_{\tau,\alpha}\, \bar k_{\tau,\alpha}(X,Y)\Big],
\end{multline}
with nonnegative weights summing to one, uniform over a log-spaced lag grid by default
(Appendix~C.1). %
Features cost $O(n\log n)$ per lag after one pass per recording
(Appendix~C.3). Algorithm~1 lists the steps and
Table~3 the settings of every experiment.

\subsection{Statistical Tests}
\label{sec:tests}
Following \citet{zhao2026stratified}, the kernel enters standard kernel tests, with
recordings as samples. Consider recordings $X_1,\dots,X_N$ with Gram matrix
$\mathbf K_{ij}=K(X_i,X_j)$ and, for two-sample tests, two groups $A$ and $B$ of sizes $n_A$ and $n_B$.

\paragraph{MMD.} The two-sample statistic is the biased estimate
$\widehat{\MMD}^2 = \mathbf a^\top \mathbf K \mathbf a$, with $a_i = 1/n_A$ on $A$ and
$-1/n_B$ on $B$ \citep{gretton2012kernel}. Since $K$ is a weighted sum of kernels, this is the
same weighted sum of per-term statistics, whose \emph{lag profile} shows which lags and
descriptors carry a difference. The witness function \\ $\hat h(X) = \tfrac1{n_A}\sum_{i\in A}K(X_i,X) - \tfrac1{n_B}\sum_{j\in B}K(X_j,X)$, \\
computed for $K$ or for one term, ranks recordings from most typical of $A$ to most
typical of $B$. 

\paragraph{HSIC.} To test dependence on a covariate $z$, such as
age or a session index, the statistic is
$\widehat{\mathrm{HSIC}} = \operatorname{tr}(\mathbf K\mathbf H\mathbf L\mathbf H)/N^2$,
where $\mathbf L$ is a Gaussian (median bandwidth) or, for a categorical covariate, delta
kernel on $z$, and $\mathbf H$ is the centring matrix \citep{gretton2005measuring}.

Both tests are calibrated by permuting labels, or the covariate, between the exchangeable
units of the design, with $p=(1+\#\{b:\,S_b\ge S\})/(1+M)$ for a statistic $S$ and its values
$S_b$ over $M$ permutations (Table~3). When
a unit has several recordings, whole units are permuted
(\cref{sec:exp-gait}); when a nuisance factor must be held fixed, labels are permuted within
its levels (Appendix~D.5). Because the bandwidths are set from all recordings without
their labels, the Gram matrix is computed once and the test has exact level at any
sample size under exchangeability. Groups should have similar
recording lengths, since shorter recordings give noisier embeddings. The same permutations give a $p$-value for every lag and
descriptor; a single-step min-P adjustment over terms controls the familywise error while
keeping their dependence.

\section{Theory}
\label{sec:theory}

This section establishes which differences between recordings \swirl{} can detect. The kernel
does not depend on the recordings' frames (\cref{prop:invariance}), and with enough recordings its
tests detect any difference in the law of an embedding
(\cref{thm:characteristic,cor:consistency}). For isotropic processes, the law of a single
descriptor can suffice: if the descriptor is a complete invariant, its law determines the dynamics up
to rotation (\cref{thm:identifiability,cor:isotropic}). Finally, we identify differences that
remain invisible by construction (\cref{rem:reversibility}).

\begin{proposition}[Invariance]
\label{prop:invariance}
For all recordings $X$ and $Y$ and all isometries $g$ and $g'$ of $\R^k$,
$K(gX,g'Y)=K(X,Y)$, where $gX=(gx_t)_t$.
\end{proposition}
The proof (Appendix~B.2) uses the fact that an isometry preserves distances and
turns the area forms and the plane $P$ together, so that $w_j$ changes at most by a sign, which the
flip average removes.

\begin{theorem}[Separation]
\label{thm:characteristic}
Let the weights and bandwidths of $K$ be positive and fixed. Then $K$ is positive definite and,
for laws $\mathbb P$ and $\mathbb Q$ of recordings, $\MMD_K(\mathbb P,\mathbb Q)=0$ if and only if,
for every term, the embedding has the same law under $\mathbb P$ and $\mathbb Q$ (for circulation, up
to the flip).
\end{theorem}
The proof (Appendix~B.3) applies to each term the fact that Gaussian kernels
on separable Hilbert spaces are characteristic \citep{ziegel2024characteristic}.

\begin{corollary}[Consistent tests]
\label{cor:consistency}
Let recordings be independent, and identically distributed within each group (MMD) or jointly
with the covariate (HSIC). The power of the
MMD test tends to $1$ as both groups grow if one of the laws in \cref{thm:characteristic} differs,
and that of the HSIC test as $N$ grows if one of these embeddings depends on the covariate. This also
holds for bandwidths that converge to positive limits.
\end{corollary}
Neither result requires stationarity or ergodicity; for stationary ergodic recordings, the
embeddings also converge to those of the process as $T\to\infty$ (Lemma~B.1).
An embedding determines the law of its descriptor up to the resolution bounded in \cref{sec:kernel}.
Terms are compared one at a time, so a difference only in the dependence between them is not detected.
The laws of the descriptors determine the process for the following class.

\begin{assumption}[Isotropic processes]
\label{ass:isotropic}
$\cM$ is compact, $G$ is a compact group of isometries acting transitively on $\cM$,
and the process is stationary Markov with a unique stationary law and a $G$-equivariant
transition kernel, $P_\tau(gx, gA) = P_\tau(x, A)$ for all $g\in G$.
\end{assumption}
The class contains isotropic diffusions and random walks on spheres and rotation groups,
and excludes position-dependent dynamics and processes driven by a hidden state. The group
$G$ is the one that the rotations of \cref{sec:setting} induce on $\cM$, which can be larger
than a group of rotations of $\cM$ itself: for a circle in a plane of $\R^3$ it is
$\Ogroup(2)$, since a half-turn about an axis in the plane reverses the circle.

\begin{theorem}[Injectivity up to rotation]
\label{thm:identifiability}
Under \cref{ass:isotropic}, let $I:\cM\times\cM\to\Omega$ be a
complete invariant of the diagonal $G$-orbits. Then $\pi_\tau$ is determined by
$\Law\big(I(x_t,x_{t+k_\tau})\big)$. For scalar $I$, the quantile function of this law is
therefore injective on lag-$\tau$ transition laws, and at $\tau=\Delta t$ it determines
the law of the chain sampled at $\Delta t$.
\end{theorem}
The proof (Appendix~B.6) uses the transitivity of $G$ and the equivariance
of $P_\tau$ to show that $\pi_\tau$ is invariant under the diagonal action. It is therefore a
mixture of the uniform laws on the orbits, whose weights are the law of $I$.

\begin{corollary}[Characteristic kernel on isotropic processes]
\label{cor:isotropic}
Under \cref{ass:isotropic} and the conditions of \cref{thm:characteristic}, if $K$ has a term at lag
$\Delta t$ that embeds the full quantile function of a complete invariant, then $K$, evaluated on the
laws of the descriptors, is characteristic on distributions of isotropic processes sampled at
$\Delta t$, modulo rotation.
\end{corollary}
The proof (Appendix~B.7) combines \cref{thm:identifiability,thm:characteristic}.
Step length is a complete invariant whenever any two pairs at equal distance are related by an
element of $G$, as for spheres $S^n$ with $n\ge2$ and rings in $\R^k$ with $k\ge3$
(Appendix~B.8). For these processes, one-dimensional laws lose nothing, which
\cref{sec:exp-sphere} checks on $S^2$. Outside the class,
where all other experiments of \cref{sec:experiments} lie, \cref{thm:characteristic} still
applies. Within or outside the class, some differences are invisible by construction:

\begin{remark}
\label{rem:reversibility}
When step length is a complete invariant, the pairs
$(x,y)$ and $(y,x)$ lie in the same diagonal orbit, so isotropic processes are reversible
at the pair level; for rings in $\R^3$ in unknown frames, no method can tell clockwise
from counter-clockwise travel. Time reversal is also invisible to \swirl{}, since it leaves step lengths
unchanged and only flips the sign of circulation.
\end{remark}

\section{Experiments}
\label{sec:experiments}

We evaluate \swirl{} on simulated dynamics, where the differences between groups are known
(\cref{sec:exp-simulated}), and on experimental recordings (\cref{sec:exp-real}). Unless stated
otherwise, all methods see the same data, with the same random isometry applied to each recording,
and we compare groups with MMD permutation tests at level $\alpha=0.05$, permuting labels between
the exchangeable units of each design. We fix \swirl{}'s settings on synthetic data, make the few
data-specific choices on development sessions or pilot subjects, and freeze them before any
confirmatory run. The static term and each descriptor alone show what each part of \swirl{}
contributes. Baselines include MMD on raw lagged pairs, the HSIC lag profile and DSA
\citep{ostrow2023beyond}, the main published competitor. Tables~3 and~4 list all
settings, and Appendix~D the full designs.

\subsection{Simulated Dynamics}
\label{sec:exp-simulated}

\begin{figure*}[t]
  \centering
  \includegraphics[width=\textwidth]{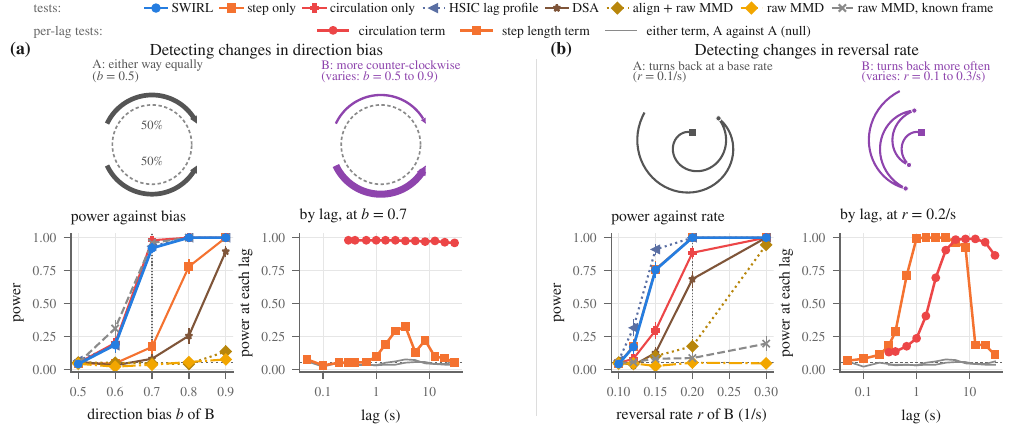}
  \caption{Ring processes: detecting a change in (a) direction bias or (b) reversal rate between
  groups A and B, with $10$ recordings per group and a random $\SO(3)$ rotation per recording. Top:
  diagrams of the two groups. In (a), arrow width shows the share of time spent in each direction; in
  (b), one path is drawn as a spiral outwards in time, starting at the square, with dots where it
  turns back. Bottom left of each panel: power against the value of $b$ or $r$ in group B. The HSIC lag
  profile nearly coincides with \swirl{} in (a), and step length only does in (b). Bottom right: power
  of the tests at each lag, without correction over lags, at the value marked by the vertical dotted
  line. Horizontal dotted lines: level $0.05$. Raw MMD with known frame is run without the rotations.
  $200$ repetitions per point ($500$ at the leftmost, null, value of $b$ and $r$); bars are 95\% intervals.}
  \label{fig:synthetic}
\end{figure*}

\paragraph{Ring processes.}
\label{sec:exp-synthetic}
We simulate noisy trajectories on a circle in $\R^3$, the geometry of the neural embeddings of
\cref{sec:exp-ca1}, and apply a random $\SO(3)$ rotation to each recording. The direction of
travel reverses at rate $r$ when unbiased, with a share $b$ of the time spent moving counter-clockwise; the
angle diffuses with coefficient $D$, and the speed depends on position, so that occupancy is
non-uniform. Group A follows a reference process, which spends equal time in
both directions ($b=0.5$) and reverses every $10$\,s on average ($r=0.1$/s). For group B, we change
one property at a time: direction bias or reversal rate (\cref{fig:synthetic}), diffusion, or speed modulation (which also changes occupancy). We compare $10$ recordings per group and also vary their length.

In \cref{fig:synthetic}, we compare \swirl{} with the other methods on direction bias and reversal
rate. \swirl{} detects both changes, with power $0.92$ at $b=0.7$ and $1.00$ at $r=0.2$/s, and its
tests at each lag show that they involve different descriptors and time scales. A direction bias is
carried by circulation, at every lag from $h$ upwards (\cref{fig:synthetic}a), whereas step length
alone has power $0.17$. A faster reversal rate is best detected by step length at lags of $1$ to
$3.5$\,s, within half a lap, and by circulation at $5$ to $13$\,s (\cref{fig:synthetic}b).
Invariance is essential: for the same direction bias, the power of raw lagged-pair MMD falls from
$0.96$ when all recordings share a frame to $0.04$ once they do not.

Figure~4 extends this comparison to changes in diffusion, speed modulation and recording
length, adds space--time Gromov--Wasserstein, and shows that all methods hold their level (type I error
at most $0.07$). No other invariant method detects all the changes as reliably. DSA compares the eigenvalues of
linear models, which are the same for either direction of travel, and detects only a strong
direction bias ($0.08$ at $b=0.7$, $0.90$ at $b=0.9$). MARBLE \citep{gosztolai2025marble} must fix one time step in advance: a step
of $0.25$\,s misses a faster reversal rate ($0.03$ at $r=0.2$/s), while a step of $3$\,s detects it
($0.70$) but loses the direction bias ($0.17$; Table~5). The HSIC lag profile is the strongest baseline: it does as well as \swirl{} on
direction bias and better on reversal rate, but is much weaker on diffusion ($0.26$ against $1.00$
at $D=0.045$) and speed modulation, and it cannot say which aspect of the dynamics changed. Over all
changes, \swirl{}'s power is at most $0.16$ below that of the best invariant method, against $0.77$
for the HSIC lag profile and $0.81$ or more for DSA and either descriptor alone
(Table~6).
Appendix~D.1 gives extended results, including alignment to principal axes,
which also misses some changes.

We also evaluate and benchmark the computational cost of a complete test, varying the
length, number and dimension of the recordings (Appendix~E). In Figure~13, \swirl{} is
the fastest method, except on recordings of $100$\,s or less, where DSA is as fast or faster. On $2{,}000$
recordings it takes $29$\,s, against $50$\,s for DSA and an estimated $43$ hours or more for methods that
solve an optimization for every pair.

\begin{figure*}[t]
  \centering
  \includegraphics[width=\textwidth]{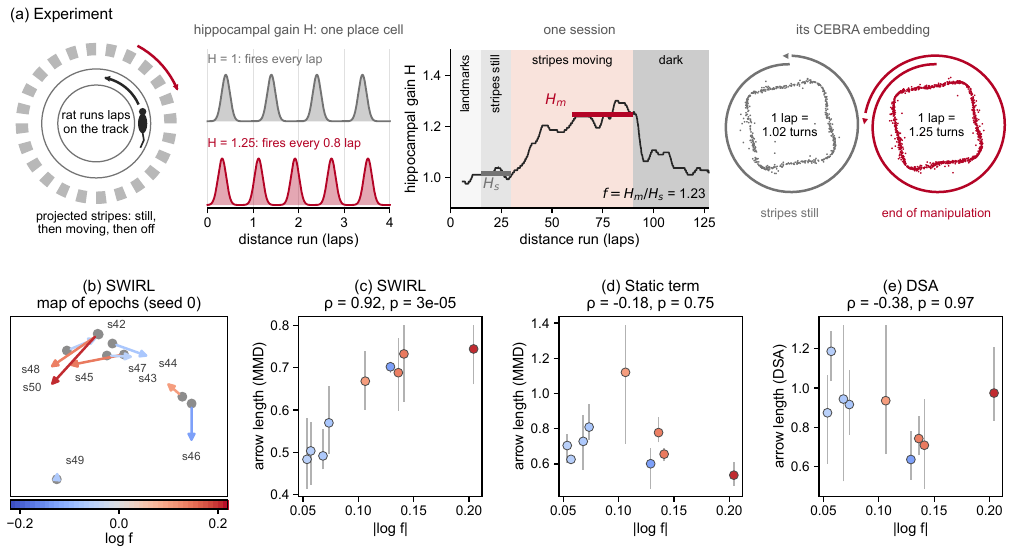}
  \caption{Hippocampal CA1 recordings, nine held-out sessions of one rat.
  (a) The hippocampal gain $H$, the number of turns of the place-cell map per lap: for a schematic cell, over one
  session (s50), and in the CEBRA embedding of the two epochs compared. (b) Map of the \swirl{} distances between epochs
  (multidimensional scaling, one CEBRA seed); arrows go from stripes stationary to the end of the manipulation.
  (c)--(e) Arrow length against $|\log f|$: mean and range over three CEBRA seeds; titles give the mean Spearman correlation
  and its exact permutation $p$-value.}
  \label{fig:ca1}
\end{figure*}

\paragraph{Attractor benchmark.}
\label{sec:exp-dsa}
This benchmark, designed for DSA \citep[Fig.~3]{ostrow2023beyond}, asks whether a method can tell
systems apart by their dynamics when their average trajectories are the same. We simulate noisy
two-dimensional systems of three classes (bistable, line and point attractors;
\citealp{galgali2023residual}), driven so that their condition averages coincide, with $100$
models per class, each in its own random $\Ogroup(2)$ frame, and score how well each method groups the models by class from one trial per condition.

\begin{table}[t]
  \caption{Attractor benchmark with one trial per condition (mean over $20$ seeds): 1-NN accuracy, spectral-clustering
  ARI (on a nearest-neighbour graph) and MMD power for the worst pair of classes at $\alpha=0.05$ (chance: $0.33$, $0$,
  $0.05$). $^\dagger$Best of eight DSA settings on $5$ of the seeds at $\sigma=0.2$
  (Table~7), scored on the other $15$. Bold: best per column.}
  \label{tab:dsa}
  \centering\small\setlength{\tabcolsep}{3pt}
  \resizebox{\columnwidth}{!}{\begin{tabular}{l@{\hspace{4pt}}ccc@{\hspace{6pt}}ccc}
\toprule
 & \multicolumn{3}{c}{$\sigma=0.05$} & \multicolumn{3}{c}{$\sigma=0.2$} \\
\cmidrule(lr){2-4}\cmidrule(lr){5-7}
method & 1-NN & ARI & power & 1-NN & ARI & power \\
\midrule
\swirl{} & \textbf{1.00} & \textbf{1.00} & \textbf{1.00} & \textbf{1.00} & \textbf{1.00} & \textbf{1.00} \\
\swirl{}, scale & \textbf{1.00} & \textbf{1.00} & \textbf{1.00} & \textbf{1.00} & \textbf{1.00} & \textbf{1.00} \\
step length only & 0.87 & 0.55 & 0.94 & 0.87 & 0.64 & 0.95 \\
\midrule
DSA & 0.99 & 0.82 & \textbf{1.00} & 0.95 & 0.51 & 0.46 \\
DSA, tuned$^\dagger$ & -- & -- & -- & \textbf{1.00} & 0.98 & \textbf{1.00} \\
\midrule
static term only & 0.49 & 0.03 & 0.03 & 0.80 & 0.34 & 0.04 \\
raw lagged-pair MMD & 0.33 & 0.00 & 0.01 & 0.41 & 0.00 & 0.01 \\
\bottomrule
\end{tabular}
}
\end{table}

In \cref{tab:dsa}, \swirl{} separates the three classes: 1-NN accuracy, ARI and power are all $1.00$
at both noise levels. Step length alone reaches an ARI of
at most $0.64$, so circulation carries part of the difference. With its tutorial settings, DSA
clusters worse, and at $\sigma=0.2$ its ARI drops to $0.51$ and its power to $0.46$. Tuning brings it close to \swirl{} (ARI $0.98$, power $1.00$), whereas \swirl{}'s lags need no tuning: its ARI is at least $0.99$ and its power $1.00$ for all five lag grids tried
(Figure~6). Clustering the full Gram matrix instead lowers its ARI to $0.53$
(Appendix~D.2). At higher noise, \swirl{} keeps power $1.00$ and its ARI falls to $0.71$, above
DSA's ($0.52$ at $\sigma=1$; Figure~7). On a subset, fastDSA loses power at high noise
($0.20$ at $\sigma=1$), and MARBLE, not invariant to two-dimensional frames, separates the
classes poorly (Appendix~D.2).

\paragraph{Isotropic processes on the sphere.}
\label{sec:exp-sphere}
The rings and attractors lie outside the class of \cref{thm:identifiability}, so we test its
prediction directly on two isotropic processes on $S^2$, where step length is a complete
invariant: Brownian motion, and a process that jumps by a fixed angle $\theta$ in a random
direction. We choose the jump rate so that the two share their occupancy and all second-order
statistics, and only the laws of the steps differ. As predicted, the step-length term at lag
$\Delta t$ alone separates them (Figure~8), with power $0.72$ at $\theta=0.05$\,rad and
$1.00$ from $0.1$. The full \swirl{} kernel, which spreads its weight over all lags, reaches $0.78$
at $0.1$ and $1.00$ from $0.2$. DSA, the static term and the HSIC lag profile do not detect the
difference at any $\theta$: they reject
in at most $9\%$ of repetitions, against $5\%$ expected (Appendix~D.3).

\subsection{Experimental Recordings}
\label{sec:exp-real}

\paragraph{Hippocampal CA1 recordings.}
\label{sec:exp-ca1}
We now turn to a change in dynamics measured independently of our method. Many neurons of the hippocampus,
here in its area CA1, are \emph{place cells}: each fires when the animal is at a particular location, so together
they act as an internal map of its position \citep{okeefe1971hippocampus}. In the Dome experiments of
\citet{madhav2024control}, rats run laps on a circular track inside projected stripes. Moving the stripes distorts
the rat's sense of distance, so the map turns faster or slower than the rat: the hippocampal gain $H$ is the
number of turns of the map per lap (\cref{fig:ca1}a). We embed the activity of all recorded cells of a session
in three dimensions with CEBRA \citep{schneider2023learnable}, giving a noisy loop
in $\R^3$, the counterpart of our rings, in a frame of its own. A change in $H$
changes how fast the trajectory travels around the loop, not the loop's shape, so
comparisons of point clouds should barely see it. In each session we compare two
epochs, stripes stationary and the end of the manipulation, resampled by distance run
to remove running speed, and ask whether their distance grows with the size of the gain change,
$|\log f|$, with $f$ the ratio of their mean $H$ (Appendix~D.4).

In \cref{fig:ca1}, we show nine sessions of one rat, held out until the design was frozen. The \swirl{} distance
grows with the size of the gain change (\cref{fig:ca1}c; Spearman $\rho = 0.92$ averaged over CEBRA seeds,
exact permutation $p = 3\times10^{-5}$), whereas the static term ($-0.18$), DSA ($-0.38$;
\cref{fig:ca1}d,e) and the HSIC lag profile ($0.29$) do not follow it. The relation holds
beyond the drift between unmanipulated epochs ($\rho = 0.71$, $p = 0.013$), and the direction
of the arrows in \cref{fig:ca1}b reflects the sign of the change ($\rho = 0.65$, $p = 0.026$; Appendix~D.4).
When the stripes are then switched off, $H$ largely returns to its stationary value where it had been raised, but
not where it had been lowered. \swirl{} follows this too: the more $H$ returns, the closer
this dark epoch moves to the stationary one ($\rho = 0.82$, $p = 0.003$), unlike with the static term ($-0.01$) and
DSA ($-0.29$; Figure~10). From the embeddings alone, without alignment, \swirl{} thus captures
changes in how fast the internal map turns, when the stripes drive it and when it relaxes, or not, in the dark.

\paragraph{Wearable gait data.}
\label{sec:exp-gait}
A body-worn sensor sits at a different orientation on every person and session, so the
frame ambiguity is physical. We analyse NONAN GaitPrint \citep{gaitprintG01, gaitprintG02,
gaitprintG03}: $126$ adults in three age cohorts, each walking $18$ four-minute trials
over two days. We use only the raw sensor-frame accelerometer of one trunk sensor at
$100$\,Hz, with a random $\SO(3)$ rotation per trial. We first ask whether the kernel recognizes a person
across days: we match each subject's day-2 trials to the day-1 trials of all $115$ subjects with both days.
We then ask whether it detects an effect of age, in a pre-registered test of $35$ older against $33$ young adults,
permuting labels between subjects. Both analyses use the raw signal and, to look beyond cadence and amplitude,
tempo and scale normalization (\cref{sec:normalization}); Holm's method corrects for the two age tests.
We add standard gait features as baselines
(Appendix~D.5).

\begin{table}[t]
  \caption{Wearable gait data, one random $\SO(3)$ rotation per trial. Re-id.: share of
  $115$ subjects whose day-2 trials are closest, in MMD, to their own day-1 trials
  (chance $0.009$). Age $p$: older vs young adults, $4{,}999$ permutations of labels between subjects; only the two \swirl{}
  $p$-values are pre-registered tests (Holm threshold $0.025$). Bottom block: inputs from
  the recording system beyond the rotated accelerometer. Bold: best re-id.\ without them.}
  \label{tab:gait}
  \centering\small\setlength{\tabcolsep}{3pt}
  \begin{tabular}{lccc}
\toprule
method & invariant & re-id. & age $p$ \\
\midrule
\swirl{}, raw & \checkmark & 0.63 & 0.23 \\
\swirl{}, tempo + scale & \checkmark & \textbf{0.77} & 0.045 \\
\midrule
magnitude $|a|$, raw & \checkmark & 0.63 & 0.23 \\
magnitude $|a|$, tempo + scale & \checkmark & 0.53 & 0.23 \\
HSIC lag profile, raw & \checkmark & 0.50 & 0.19 \\
HSIC lag profile, tempo + scale & \checkmark & 0.52 & 0.22 \\
cadence & \checkmark & 0.14 & 0.065 \\
RMS & \checkmark & 0.03 & 0.55 \\
DSA & \checkmark & 0.31 & 0.044 \\
raw lagged-pair MMD & -- & 0.00 & 0.80 \\
\midrule
\multicolumn{4}{l}{\emph{with input beyond the rotated accelerometer}} \\
stride waveform, Kabsch (heel strikes) & \checkmark & 0.97 & 0.016 \\
joint angles, ref.\ (anatomical frame) & n/a & 0.90 & 0.007 \\
\bottomrule
\end{tabular}

\end{table}

In \cref{tab:gait}, \swirl{} identifies $77\%$ of the subjects from one rotated accelerometer (chance: $1\%$), more
than any other method using only this signal; the closest are the acceleration magnitude $|a|$ ($63\%$) and the HSIC
lag profile ($52\%$). On the raw signal \swirl{} only equals the magnitude, but normalizing tempo and scale helps
\swirl{} and lowers the magnitude to $53\%$. This suggests that what identifies a person is less their
cadence ($14\%$ alone) or amplitude ($3\%$) than how the acceleration vector moves within the stride, which its magnitude
captures only in part. Raw lagged-pair MMD never finds the right subject, so invariance is essential.

The evidence for an effect of age is weaker. \swirl{}'s $p$-value is $0.23$ on the raw signal and $0.045$ with tempo and
scale normalized, above the Holm threshold of $0.025$; DSA gives a similar value ($0.044$). Subjects of the two groups
overlap widely (Figure~12b), which limits the power of subject-level tests. The lag profile shows what \swirl{} adds
to a $p$-value: it places the difference within the step, in step length at $0.32$ strides, the only term that survives
correction over all lags and descriptors (adjusted $p=0.037$; Figure~12a). The same kernel and settings
thus recognize individuals, compare groups and point to the time scale at which they differ, without
sensor calibration or gait events.

\section{Discussion}
\label{sec:discussion}
\swirl{} compares trajectories recorded in unrelated frames through the laws of invariant
lagged descriptors. Because it aligns no frames and trains no model, the same kernel applies to neural embeddings
fitted separately and to sensors worn differently, and the same features, computed once per recording, give the test,
the comparison of individual recordings and the lag profile. A test is therefore cheap:
$29$\,s for $2{,}000$ recordings, against days for methods that solve an optimization for every pair (Appendix~E).
A rejection can always be interpreted: it cannot come from the frames,
and the lag profile locates the time scales and descriptors behind it. In the hippocampus, this made it possible to follow
a change in dynamics, confirmed by an independent measurement, that leaves the shape of the trajectory unchanged; in gait,
to recognize a person whatever the orientation of their sensor. With settings fixed
in advance, \swirl{} was competitive on simulated and experimental data. Invariance has a price: when a common
frame or reliable events are available, as with joint angles or heel strikes in gait, methods that use them do better.

A non-rejection is weaker evidence. The descriptors determine the process only for
isotropic processes; outside that class, time reversal (\cref{rem:reversibility}),
dependence on longer histories and, under the sum kernel, changes in how terms co-vary
leave the features unchanged. The hippocampal results, obtained in one rat, should be extended to more animals,
and the age comparison in gait to larger cohorts. Natural extensions are identifiability for position-dependent
dynamics and several circulation planes.

\paragraph{Use of AI tools.} We used Claude (Anthropic) to help write code and text; the authors reviewed all of it and take full responsibility for the content.

\end{document}